\documentclass[preprint,12pt,numbers]{elsarticle}

\usepackage{amsmath,amssymb,amsfonts,amsthm,mathtools}
\usepackage{bm}
\usepackage{lmodern}
\usepackage{anyfontsize}
\usepackage{tikz}
\usetikzlibrary{arrows.meta}
\usepackage{graphicx}
\graphicspath{{Figures/}{figures/}}
\usepackage{booktabs}
\usepackage{multirow}
\usepackage{array}
\usepackage{tabularx}
\usepackage{enumitem}
\usepackage[hidelinks]{hyperref}
\usepackage{caption}
\DeclareCaptionType{analysisplot}[Analysis plot][Analysis plots]

\usepackage{subcaption}
\usepackage{float}
\usepackage{xcolor}
\usepackage{colortbl}
\definecolor{tablehead}{HTML}{E4EFF7}
\definecolor{tabrule}{HTML}{B5C9D5}
\definecolor{tabtext}{HTML}{203E59}
\newcommand{\tabhead}[1]{{\color{tabtext}\sffamily\bfseries #1}}
\newcolumntype{L}[1]{>{\raggedright\arraybackslash}p{#1}}
\usepackage{placeins}
\usepackage{url}

\journal{Knowledge-Based Systems}

\newcommand{\OURS}{\textnormal{SMANet}}
\newcommand{\ieeg}{iEEG}
\newcommand{\BCE}{\operatorname{BCE}}
\newcommand{\vect}{\operatorname{vec}}

\newcommand{\softmax}{\operatorname{softmax}}
\newtheorem{proposition}{Proposition}
\begin{document}
\lefthyphenmin=3
\righthyphenmin=3
\begin{frontmatter}
\title{Gated multi-view prototype learning with an implicit graph representation for seizure onset zone localization}

\author[1,2]{Ghazaleh Khodabandelou\corref{cor1}}
\ead{ghazaleh.khodabandelou@u-pec.fr}

\author[2,3]{Marius George Linguraru}

\author[2]{Syed Muhammad Anwar}

\cortext[cor1]{Corresponding author}

\address[1]{Université Paris-Est Créteil (UPEC),
Laboratoire Images, Signaux et Systèmes Intelligents (LISSI),
F-94010 Créteil, France}

\address[2]{Sheikh Zayed Institute for Pediatric Surgical Innovation,
Children's National Hospital, Washington, DC, USA;
Division of Epilepsy and Clinical Neurophysiology,
Children's National Hospital, Washington, DC, USA}

\address[3]{Departments of Radiology and Pediatrics,
George Washington University, Washington, DC, USA}

\begin{abstract}
Intracranial EEG recordings vary across patients and recording sites, making it difficult to identify which signal patterns support seizure onset zone localization. We present SMANet, a model that combines raw waveforms and Morlet time-frequency features to assign each recording window to four banks of eight learned prototypes. A signal-dependent gate weights the contribution of each bank. We show that these weighted affinities define a bipartite graph between windows and prototypes. The overlap between the gate weights bounds the similarity of two windows. The resulting window and channel kernels are positive semidefinite with rank at most 32, so channel similarities can be computed without constructing a full window similarity matrix. On an internal patient-disjoint split of Omni-iEEG, channel localization yielded an area under the receiver operating characteristic curve (AUROC) of 0.855 for SMANet and 0.740 for a raw waveform baseline. The corresponding areas under the precision-recall curve were 0.460 and 0.300. Across the three sources with channel labels, the AUROC differences ranged from 0.115 to 0.120. A separate outcome head conditioned on the recorded resection yielded an AUROC of 0.775 for Engel class I. These single-run results describe discrimination within the study cohort. The graph formulation identifies how prototype selection constrains similarity across recordings.
\end{abstract}
\end{frontmatter}

\section{Introduction}
\label{sec:intro}

For patients undergoing evaluation for epilepsy surgery, a central question
is which recorded brain regions are implicated in seizure generation and how
their spatial distribution relates to the proposed or completed resection.
Intracranial electroencephalography (\ieeg{}) provides direct measurements of
brain activity at high temporal resolution and contributes to this
assessment~\citep{rosenow2001presurgical,jayakar2016diagnostic}.
Automated analysis of interictal recordings can support expert review by
assigning channel-level scores and summarizing their distribution across
resected and preserved channels. The seizure onset zone (SOZ) supplies a
clinical localization target, rather than a complete map of tissue whose
removal would guarantee seizure freedom.

Existing approaches provide several routes to these tasks. Methods based on high-frequency oscillations (HFOs)
detect or refine pathological events before aggregating their
evidence~\citep{fedele2017resection,ren2021identification,zhang2022refining,
zhang2024pyhfo,ding2025pyhfo2}. Other methods learn from waveform or spectral
representations, combine interictal biomarkers, or model normative and
connectivity patterns~\citep{wang2022seegnet,wang2022mebmsc,
taylor2022normative,pilet2025predicting}. Joint localization and surgical
outcome prediction have also been studied~\citep{amir2025dualtask}.
Omni-\ieeg{} brings these questions into a multicenter benchmark with
harmonized metadata and clinically defined endpoints~\citep{duan2026omni}.

This setting raises two linked representation choices. First, a channel can
contain several interictal signal patterns, while acquisition differences
introduce variation that need not be relevant to localization. A model should
accommodate useful heterogeneity without assigning diagnostic meaning to
every source-specific feature. Second, a channel score and a surgical outcome
are different prediction units. Relating them requires an explicit summary
of score distribution with respect to the resection, rather than assuming that high channel scores imply postoperative seizure freedom.

\paragraph{Gated multi-view representation} We address these choices with \OURS{}. Raw-waveform and Morlet
time-frequency encoders supply complementary inputs to a gated prototype
representation. Each window is compared with multiple learned reference
banks, and a gate computed from that same window weights their affinities
before classification. The gate therefore controls which reference patterns
contribute to the channel score; its banks are not predefined centers or
clinical subtypes. Transformation consistency and source-adversarial learning
serve distinct roles: the former regularizes paired signal views, while the
latter discourages acquisition-source discrimination. At the patient level,
the model combines the fraction of predicted score mass inside the resection
with mean scores inside and outside it. These features distinguish relative
coverage from the absolute level of the model's channel scores.

Prototype learning and domain generalization already have precedents in
EEG~\citep{musellim2022prototype,gao2024prototype,wang2022seegnet}.
The methodological focus here is the signal-dependent organization of
multi-view prototype affinities and its connection to resection-aware
patient aggregation for interictal SOZ localization. This yields a concrete
representation and aggregation design whose overall performance is evaluated
against an internal raw-signal baseline.

\paragraph{A graph interpretation of the gate} We ask when two recording windows can be similar in the learned representation. The answer depends on both the prototypes they match and the weights their gates assign to the corresponding banks. We express these two contributions as edge weights in a bipartite graph and derive a bound on the similarity that two windows can attain. The same representation yields a channel similarity matrix through averaging. This analysis describes the existing features without adding a graph layer or changing the training objective.

Within a bank, gating preserves the ratios of positive prototype affinities. Across banks it can change which matches dominate.

\paragraph{Resection-aware aggregation} At the patient level, the mean scores inside and outside the resection preserve information about score magnitude that relative coverage alone can obscure.

We evaluate this design primarily by its ability to rank SOZ channels. The secondary analysis examines Engel class I outcome conditional on the recorded resection. We also compare configurations and examine performance separately for each source with SOZ labels.

\subsection{Related Work}
\label{sec:related}

\subsubsection{HFO-Centric and Event-Based Pathology Modeling}

Early clinical studies showed that resection of HFO-generating tissue is
associated with improved seizure
outcome~\citep{fedele2017resection}, motivating event-centric biomarker
pipelines.
Subsequent machine learning efforts focused on distinguishing pathological from
physiological HFOs, spike-associated from non-spike HFOs, and epileptogenic
from non-epileptogenic
events~\citep{ren2021identification,zhang2022refining,monsoor2023optimizing}.
PyHFO provides software for
HFO detection, classification, and expert
review~\citep{zhang2024pyhfo,ding2025pyhfo2}.
Recent EEG studies have also explored
complementary spectral representations and multi-view EEG architectures for
epilepsy analysis, including phase/power spectrogram modeling and
spatial-spectral-temporal learning~\citep{liu2025phase,zhang2026dualstream}.
These methods are informative for automated seizure analysis but remain focused
on scalp-EEG detection or disease-specific classification rather than
multicenter presurgical \ieeg{} localization.

\subsubsection{Channel-Level Pathological Region Identification}

SEEG-Net is a representative deep learning model for cross-subject pathological
activity detection in stereoelectroencephalography (SEEG), combining multiscale convolution with a
domain-generalization objective~\citep{wang2022seegnet}.
Other approaches combine multiple interictal biomarkers for single-contact SOZ
localization~\citep{wang2022mebmsc} or leverage normative mapping~\citep{taylor2022normative}
and functional connectivity-based SOZ prediction~\citep{pilet2025predicting}.
Amir et al.~\citep{amir2025dualtask} investigated joint SOZ localization and
outcome prediction with graph learning on seizure recordings from a smaller
cohort. Their ictal, window-based evaluation differs from the interictal,
patient-disjoint setting considered here. Recent work has also shown that interictal \ieeg{}
features can support patient-specific epileptogenic-network estimation and
surgical-outcome prediction~\citep{partamian2025interictal}, while a recent
critical review emphasizes generalization, reproducibility, and clinically
appropriate validation as continuing challenges~\citep{daida2025review}.

Network-based analyses provide complementary perspectives on intracranial
signal organization. Sanz-Garc\'{i}a et al.~\citep{sanz2022spectral} combined
spectral and network measures to characterize focal seizure types and phases.
Chen et al.~\citep{chen2025causal} used phase-transfer-entropy-derived causal
influence features for SOZ localization and surgical outcome prediction,
with random-forest and logistic-regression models, respectively. These studies
establish relevant precedents for relating intracranial signal structure to
clinical endpoints. \OURS{} instead learns gated prototype representations
from raw and Morlet views and connects channel scores to outcome modeling
through an explicit resection-aware summary.

A related prior Riemannian study~\citep{khodabandelou2026argspd}
investigated symmetric positive definite (SPD) covariance descriptors and affine-invariant prototype
distances for channel-level SOZ localization. Here, \OURS{} uses Euclidean distances in a learned embedding, weights banks of prototypes for each window, and relates channel scores to the recorded resection.

\subsubsection{Multicenter Resources, Benchmarks, and Baselines}

Omni-\ieeg{}~\citep{duan2026omni} assembles a 302-patient multicenter benchmark
with 178~hours of recordings, harmonized metadata, expert-labeled pathological
HFO events, and clinically grounded tasks, standardizing both event-based
baselines (PyHFO-Omni) and segment-based baselines (SEEG-Net, CLAP-based
transfer, TimeConv-CNN).

\subsubsection{Representation Learning and Cross-Domain Transfer}

CLAP-based transfer and vision-style time-frequency modeling were benchmarked
as competitive segment-based alternatives in Omni-\ieeg{}
\citep{duan2026omni,wu2023clap}.
Relevant neural architectures include EEGNet for EEG
decoding~\citep{lawhern2018eegnet}, PatchTST for time-series
forecasting~\citep{nie2023patchtst}, and TimesNet for general time-series
analysis~\citep{wu2023timesnet}. These works provide architectural context;
their original publications are not evidence of SOZ-localization performance.
Related subject-independent \ieeg{} and seizure models have also investigated
multi-task learning and domain generalization~\citep{sun2025multitask,deng2025fourier}.
Other studies address
multi-source domain adaptation for EEG~\citep{xu2025multisource}, prototype
learning for open-set EEG recognition~\citep{han2025prototype}, and trusted
multi-view clinical EEG modeling with uncertainty quantification
~\citep{zuo2026trusted}. These works reinforce the importance of
cross-domain robustness, structured latent references, and reliability, but do
not address the same combination of multicenter presurgical \ieeg{},
pathological-channel localization, and resection-aware outcome modeling.
Prototype-based robustness has direct precedents. Musellim et al.~\citep{musellim2022prototype} studied prototype-based domain
generalization for subject-independent BCI, and Gao et al.~\citep{gao2024prototype}
combined prototype and contrastive learning for \ieeg{} seizure prediction.
These antecedents motivate a narrower comparison with \OURS{}: gated prototype
banks for SOZ-channel scoring, followed by resection-conditioned aggregation.
This distinction defines the representation studied here; the isolated
benefit of gating remains a separate experimental question.
More generally, domain-adversarial learning discourages source-identifying
information in latent features~\citep{ganin2016domain}, while geometric deep
learning formalizes the broader role of invariance and symmetry in
representation design~\citep{bronstein2021geometric}. In contrast to a single
homogeneous embedding, the present work combines nuisance consistency with a
soft prototype-organized latent atlas.

\section{Methods}
\label{sec:methods}

\subsection{Dataset, Benchmark, and Clinical Tasks}
\label{sec:dataset}

We build the study around Omni-\ieeg{}~\citep{duan2026omni}, a multicenter
benchmark comprising 302 presurgical patients and 178~hours of high-resolution
recordings. These resource totals are not the sample size of every internal
endpoint; task eligibility and the internal split determine the analyzed cohorts.
Following the benchmark protocol~\citep{duan2026omni}, channel-level positives
are SOZ channels, and reliable negatives are preserved channels from
seizure-free patients.
SOZ annotations take precedence as positive labels. Among non-SOZ channels,
resected channels and channels from non-seizure-free patients are treated as
ambiguous and excluded from the clean channel-level evaluation.
Channels are segmented into non-overlapping one-minute windows resampled to
1000~Hz, and the distribution of scores relative to the resection is summarized for each patient.

\paragraph*{Dataset split}
Each patient was assigned to exactly one of the training, validation, or test sets. The
split was stratified by acquisition source and surgical outcome whenever
possible to preserve source and outcome balance. The analysis uses aggregate results from a single patient-disjoint split. Split-specific patient counts and individual predictions were unavailable for independent recalculation.
The official Omni-\ieeg{} benchmark uses a subject-level 60/40 train/test
split~\citep{duan2026omni}. Because the internal split used here is not
protocol-identical to that published benchmark split, Omni-\ieeg{} baseline
numbers are treated as external contextual references rather than strict
head-to-head comparisons.

\subsection{Problem Setting and Notation}

Let $i \in \{1,\dots,N\}$ index patients, $c \in \mathcal{C}_i$ index channels
for patient $i$, and $m \in \{1,\dots,M_{ic}\}$ index non-overlapping
one-minute interictal windows extracted from channel $c$.
After benchmark-standardized preprocessing, each segment is resampled to
1000~Hz and represented as
\[
 x_{icm}\in\mathbb{R}^{T}, \qquad T=60\times1000.
\]
A Morlet time-frequency representation is computed as
\[
 W_{icm}=\mathcal{W}(x_{icm})\in\mathbb{R}^{F\times T'},\qquad f\in[10,300]~\text{Hz}.
\]
For the main pathological-region localization task, labels follow the
Omni-\ieeg{} clean-label protocol: $y^{\mathrm{ch}}_{ic}=1$ for SOZ channels and
$y^{\mathrm{ch}}_{ic}=0$ only for preserved channels from seizure-free patients.
Ambiguous channels are excluded from the clean channel-level loss and
held-out localization evaluation. At the patient level,
$y_i^{\mathrm{out}}=1$ denotes Engel~I seizure freedom and
$y_i^{\mathrm{out}}=0$ denotes an outcome other than Engel class I.

\begin{figure}[htbp]
    \centering
    \makebox[\linewidth][c]{\begin{minipage}{1.24\linewidth}\centering\input{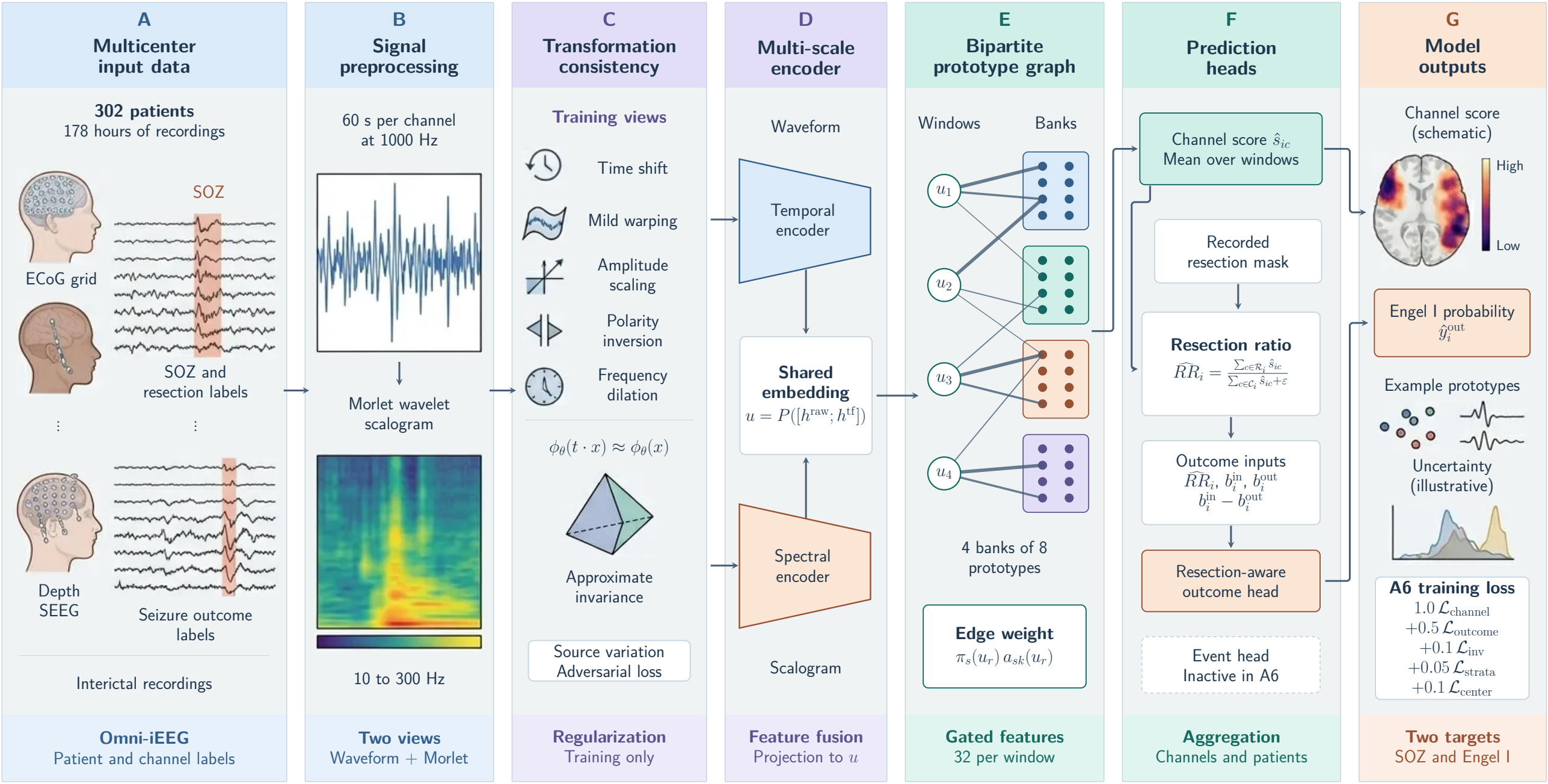}\end{minipage}}
    \caption{\textbf{Conceptual overview of the SMANet framework.} Panels A to G show the recordings, waveform and Morlet views, transformations, encoders, the window-to-prototype graph, prediction heads and illustrative outputs. Panel E shows a subset of edges for clarity. Line width represents gated affinity. OpenAI Codex assisted with the schematic and its LaTeX labels. The broader design includes optional tasks. Table~\ref{tab:arch} and Eq.~\ref{eq:total_loss} specify the components and loss terms used in A6.}
\label{fig:pipeline}
\end{figure}
\FloatBarrier
Figure~\ref{fig:pipeline} summarizes the full design. In A6 the four prototype banks are learned without assigning them to recording modalities. The edge weights in panel E are the coordinates defined in Eq.~\ref{eq:bipartite}. The transformation loss encourages consistency without assuming an exact quotient space. The event head and calibration penalty are inactive. The final panel illustrates possible outputs, including uncertainty displays that were not evaluated in this study.

\subsection{Transformation Consistency in Multicenter \ieeg{}}
\label{sec:quotient}

Let $\mathcal{X}$ be the signal space and let $\mathcal{T}$ denote the family
of transformations used in training: time shifts, amplitude scaling, polarity
inversion, mild temporal warping, and limited frequency perturbations.
For $t\in\mathcal{T}$, $t\!\cdot\!x$ denotes the transformed waveform.
The intended consistency condition is
\[
 \phi_\theta(t\!\cdot\!x)\approx\phi_\theta(x),\qquad
 \phi_\theta:\mathcal{X}\rightarrow\mathbb{R}^{d}.
\]
A transformation-averaged classification objective can be expressed as
\[
 \min_{\theta,\omega}\frac{1}{|\mathcal{D}|}
 \sum_{(x,y)\in\mathcal{D}}\mathbb{E}_{t\sim\mathcal{T}}
 \left[\ell\left(y,h_\omega(\phi_\theta(t\!\cdot\!x))\right)\right].
\]
This augmented risk encourages accurate predictions on transformed inputs~\citep{bronstein2021geometric}. The separate consistency term below penalizes differences between embeddings. The transformation family is not
assumed to form a group; the implemented regularizer is specified below.

The assumption that a transformation preserves the localization label is
conditional on its type and magnitude. In particular, amplitude and frequency
content can carry pathological information. Acquisition source and referencing
are not represented as single-waveform group actions; source effects are
addressed separately by the adversarial loss.

\subsection{Soft Stratified Prototype Representation}

The fused feature distribution can contain several signal regimes. We use
$S$ prototype banks, with each bank serving as a local set of reference
embeddings. Here, a ``stratum'' is a softly gated bank of Euclidean reference
vectors. Banks are learned jointly from the data and are not assigned
predefined acquisition-source or physiological labels. Their clinical
interpretation is considered separately from their predictive role.

A soft gate with learned weights $W_g$ and bias $b_g$ assigns each segment to strata.
\[
 \pi(u)=\softmax(W_g u+b_g),\qquad \pi_s(u)\in[0,1],\quad \sum_{s=1}^{S}\pi_s(u)=1.
\]
This soft stratification avoids hard discontinuities and allows segments close
to boundaries between signal regimes to contribute to more than one stratum.
The number of strata $S$ and prototypes per stratum $K_s$ are selected by
validation-set AUROC; the implemented configuration uses $S=4$ and $K_s=8$.

\subsection{Signal Views and Optional Geometric Extension}

The raw waveform and Morlet views are used in the reported full model. For a
segment $x_{icm}$, the raw branch encodes local temporal morphology,
\[
 h^{\mathrm{raw}}_{icm}=E_{\mathrm{raw}}(x_{icm})\in\mathbb{R}^{d_r},
\]
while the time-frequency branch encodes spectral morphology,
\[
 h^{\mathrm{tf}}_{icm}=E_{\mathrm{tf}}(W_{icm})\in\mathbb{R}^{d_t}.
\]
The optional geometric branch constructs a regularized second-moment descriptor from
intermediate features $Z_{icm}\in\mathbb{R}^{d_z\times L}$,
\[
 \Sigma_{icm}=\frac{1}{L}Z_{icm}Z_{icm}^{\top}+\lambda I,
 \qquad \Sigma_{icm}\in\mathrm{SPD}(d_z),
\]
where $\lambda>0$; it is a covariance descriptor if the feature rows are
centered. A comparison of SPD matrices can use the affine-invariant Riemannian metric (AIRM)
\[
 d_{\mathrm{AIRM}}(A,B)=\left\|\log\left(A^{-1/2}BA^{-1/2}\right)\right\|_F.
\]
A log-domain feature vector for an optional SPD encoder can be defined as
\[
 h^{\mathrm{spd}}_{icm}=E_{\mathrm{spd}}(\Sigma_{icm})
 =\vect\bigl(\log(\Sigma_{icm})\bigr)\in\mathbb{R}^{d_z^2}.
\]
Euclidean distances between these log-domain vectors are not generally the
AIRM distance between the original matrices. In the reported main results,
the raw and time-frequency branches are active;
the SPD branch is retained as a modular geometric extension and is not active
in the documented A6 run. The matrices $\Sigma_{icm}$ and
$d_{\mathrm{AIRM}}$ therefore describe an available Riemannian branch rather
than the source of the reported A6 gains. Explicit SPD prototype learning for SOZ localization was investigated
separately in related prior work~\citep{khodabandelou2026argspd}. While the prototype-atlas distance
$d_s$ is Euclidean in the present compact implementation
(Section~\ref{sec:arch}), the formulation above provides a direct path toward
a future Riemannian atlas.

\subsection{Consistency Regularization}

For each segment, two nuisance-transformed views $t_1\!\cdot\!x$ and
$t_2\!\cdot\!x$ are sampled from $\mathcal{T}$. Their embeddings are
encouraged to coincide through
\[
 \mathcal{L}_{\mathrm{inv}}=
 \mathbb{E}_{x\sim\mathcal{D},\,t_1,t_2\sim\mathcal{T}}\left[
 \left\|q_\eta\bigl(\phi_\theta(t_1\!\cdot\!x)\bigr)-
 q_\eta\bigl(\phi_\theta(t_2\!\cdot\!x)\bigr)\right\|_2^2\right],
\]
where $q_\eta$ is a small projection head used only for the invariance loss.
The regularizer acts on paired projected embeddings alongside the
supervised objectives. It encourages agreement under the training
transformations without enforcing exact invariance of the classifier.
At inference, each window uses one unaugmented forward pass.

\subsection{Architecture and Implemented Configuration}
\label{sec:arch}

The implemented \OURS{} network combines raw temporal and Morlet
time-frequency encoders with a fusion projection, a stratified prototype
atlas, and prediction heads for channel pathology and patient-level outcome. The fusion vector is
\[
 u_{icm}=P\left([h^{\mathrm{raw}}_{icm};h^{\mathrm{tf}}_{icm}]
 \right)\in\mathbb{R}^{d_u}.
\]
The optional extension appends $h^{\mathrm{spd}}_{icm}$ before projection;
it is not part of the reported two-view model. The compact
reported A6 configuration uses the raw and time-frequency views, nuisance
consistency, prototype atlas, resection-aware outcome head, and source-adversarial
term.

\begin{table}[!htbp]
\centering
\arrayrulecolor{tabrule}
\caption{Implemented compact \OURS{} configuration used for the reported Omni-\ieeg{}
experiments. The settings describe the A6 run.
}
\label{tab:arch}
\small
\setlength{\tabcolsep}{2.2pt}
\renewcommand{\arraystretch}{1.00}
\begin{tabular}{L{0.31\columnwidth}L{0.32\columnwidth}L{0.32\columnwidth}}
\toprule
\rowcolor{tablehead}
\tabhead{Component} & \tabhead{Specification} & \tabhead{Value} \\
\midrule
Input window & Non-overlapping segment & 60~s at 1000~Hz \\
Waveform length & Samples per segment & $T=60{,}000$ \\
Spectral view & Morlet band & 10 to 300~Hz \\
\midrule
Active branches & Segment encoders & Raw + Morlet TF \\
SPD branch & Covariance descriptor & Modular extension; off in main run \\
Fusion & Branch combination & Concatenation + projection \\
$S$, strata & Number of latent strata & 4 \\
$K_s$, prototypes & Prototypes per stratum & 8 \\
Atlas & Stratified prototype layer & Enabled in A6 \\
Invariance loss & Nuisance consistency & Enabled in A2, A3, A4, A6 \\
Outcome head & Resection-aware prediction & Enabled in A4 and A6 \\
Source regularization & Gradient reversal & Enabled in A6 \\
Channel aggregation & Window-to-channel & Mean score \\
Patient aggregation & Resection summary & $\widehat{RR}_i$ + burden features \\
\midrule
Optimizer & Optimizer class & AdamW \\
Learning rate & AdamW LR & $3\times10^{-4}$ \\
Batch size & Segment mini-batch & 16 \\
Epochs & Final compact run & 15 \\
Training rows & Final compact run & 245{,}926 \\
Validation rows & Validation subset & 12{,}000 \\
Checkpoints & Saved models & best + last \\
Trainable parameters & Full compact model & 270{,}869 \\
\midrule
$\lambda_{\mathrm{channel}}$ & Channel loss weight & 1.0 \\
$\lambda_{\mathrm{outcome}}$ & Outcome loss weight & 0.5 \\
$\lambda_{\mathrm{inv}}$ & Invariance loss weight & 0.1 \\
$\lambda_{\mathrm{strata}}$ & Stratum loss weight & 0.05 \\
$\lambda_{\mathrm{center}}$ & Center loss weight & 0.1 \\
$\beta_{\mathrm{div}}, \beta_{\mathrm{bal}}$ & Regularization weights & 0.01, 0.01 \\
\bottomrule
\end{tabular}
\end{table}
\FloatBarrier

As shown in Table~\ref{tab:arch}, A6 uses
the raw and Morlet branches, nuisance consistency, prototype atlas, outcome
head, and center regularization, while the SPD branch and optional auxiliary
event, anatomy, and calibration objectives are not active contributors to A6.

\subsection{Stratified Prototype Atlas}

Within stratum $s$, let $\{p_{s1},\ldots,p_{sK_s}\}\subset\mathbb{R}^{d_u}$ be
learned prototypes. The squared distance from a fused embedding to prototype $p_{sk}$ is
\[
 D_{sk}(u)=d_s(u,p_{sk})^2,
\]
where $d_s$ is Euclidean in the compact implementation and can be replaced by a
Riemannian or Mahalanobis metric in future extensions. For a positive bandwidth $\tau_s$, prototype affinities are
\[
 a_{sk}(u)=\exp\left(-\frac{D_{sk}(u)}{\tau_s}\right),
\]
and the atlas representation is
\[
 z(u)=\bigl[\pi_1(u)a_{11}(u),\ldots,\pi_1(u)a_{1K_1}(u),\ldots,
 \pi_S(u)a_{SK_S}(u)\bigr].
\]
Each coordinate combines two factors. $a_{sk}(u)$
measures affinity to an individual reference, whereas $\pi_s(u)$ weights the
bank containing that reference. Uniform bank weights reduce this expression
to a fixed rescaling of the concatenated affinity vectors. Learned weights
instead modulate those vectors as a function of the input. This describes
the role of gating in the representation, rather than a measured advantage
over an equally sized flat prototype bank.

For a mini-batch of $N_b$ windows, the prototype regularizers encourage compact assignments and diversity within each bank,
\[
 \mathcal{L}_{\mathrm{comp}}=
 \frac{1}{N_b}\sum_{b=1}^{N_b}\sum_{s=1}^{S}\pi_s(u_b)
 \min_k \|u_b-p_{sk}\|_2^2,
\]
\[
 \mathcal{L}_{\mathrm{div}}=
 \sum_{s=1}^{S}\sum_{k<\ell}\exp\left(-\frac{\|p_{sk}-p_{s\ell}\|_2^2}{\rho}\right),
\]
where $\rho>0$ sets the scale of the diversity penalty.
A mild stratum-balance term penalizes unequal average gate use,
\[
 \mathcal{L}_{\mathrm{bal}}=\sum_{s=1}^{S}\left(\frac{1}{N_b}\sum_{b=1}^{N_b}\pi_s(u_b)-\frac{1}{S}\right)^2.
\]
We write
\[
 \mathcal{L}_{\mathrm{strata}}=\mathcal{L}_{\mathrm{comp}}+\beta_{\mathrm{div}}
 \mathcal{L}_{\mathrm{div}}+\beta_{\mathrm{bal}}\mathcal{L}_{\mathrm{bal}}.
\]

\subsection{The implicit bipartite graph of gated prototypes}
\label{sec:graph}

Consider two windows that match similar prototypes. Even when the matches
are strong, their contribution to similarity depends on whether the gate
emphasizes the same banks in both windows. We can make this dependence
explicit using a weighted bipartite graph. Related anchor graph methods
connect observations to a smaller set of reference points for scalable
semi-supervised learning~\citep{liu2010anchor}. Here the references are
learned prototypes, and the classifier consumes the incident weights of
each window directly.

Fix the trained model and index the $n$ windows of one patient by $r$.
Let $M=\sum_{s=1}^{S}K_s$ and let $j=(s,k)$ index a prototype. The two
node sets are the windows and the $M$ prototypes. Define the biadjacency
matrix $B\in\mathbb{R}^{n\times M}$ by
\begin{equation}
 B_{r,(s,k)}=\pi_s(u_r)\exp\!\left(-\frac{D_{sk}(u_r)}{\tau_s}\right).
 \label{eq:bipartite}
\end{equation}
Here $B_{r,:}=z(u_r)$ exactly. The gate weights sum to one over banks, but the
incident weights need not sum to one over prototypes. The adjacency
matrix and its square are
\[
 \mathcal A=\begin{pmatrix}0&B\\B^\top&0\end{pmatrix},\qquad
 \mathcal A^2=\begin{pmatrix}BB^\top&0\\0&B^\top B\end{pmatrix}.
\]
The window block $K=BB^\top$ sums products of edge weights along
two-step walks through shared prototypes. Its diagonal retains the
squared feature norms.

\begin{proposition}[Window similarity and gate overlap]
\label{prop:kernel}
For fixed model parameters, $K$ is positive semidefinite and
$\operatorname{rank}(K)\leq\min(n,M)$. For any permutation matrix $P$
on windows, the reordered representation and kernel are $PB$ and
$PKP^\top$. Moreover,
\begin{equation}
 0\leq K_{rt}\leq \sum_{s=1}^S K_s\pi_s(u_r)\pi_s(u_t).
 \label{eq:overlap}
\end{equation}
\end{proposition}
\begin{proof}
For any $v\in\mathbb R^n$, $v^\top K v=\|B^\top v\|_2^2\geq0$.
The null spaces of $K$ and $B^\top$ coincide, so $K$ has the same
rank as $B$. Each row in Eq.~\ref{eq:bipartite} depends only on its
window and the fixed parameters. Reordering windows thus gives $PB$,
whose Gram matrix is $PKP^\top$. Finally,
\[
 K_{rt}=\sum_{s=1}^S\pi_s(u_r)\pi_s(u_t)
          \sum_{k=1}^{K_s}a_{sk}(u_r)a_{sk}(u_t).
\]
Each affinity lies in $(0,1]$, so the inner sum is bounded by $K_s$.
\end{proof}

In A6, four banks of eight prototypes give $M=32$. The bound in
Eq.~\ref{eq:overlap} becomes $8\langle\pi(u_r),\pi(u_t)\rangle$.
Uniform gates give an upper bound of 2. Gates that concentrate on
different banks drive the bound toward zero. Conversely, two windows
can select the same bank yet have low similarity if they match
different prototypes within it.

\paragraph{From windows to channels}
Let $I_c$ be the nonempty set of windows from channel $c$ of this patient.
Set $R_{cr}=1/|I_c|$ for $r\in I_c$ and zero otherwise. The channel
features $RB$ induce the kernel
\[
 K_{\mathrm{ch}}=RKR^\top=(RB)(RB)^\top,\qquad
 (K_{\mathrm{ch}})_{cd}=\frac{\sum_{r\in I_c}\sum_{t\in I_d}K_{rt}}
 {|I_c|\,|I_d|}.
\]
It remains positive semidefinite with rank at most 32 in A6. It can be
computed from the channel means without storing the $n\times n$
window kernel.

The gate also constrains similarity at the channel level. Let
$\bar{\pi}_c=|I_c|^{-1}\sum_{r\in I_c}\pi(u_r)$ be the mean gate vector of
channel $c$. Averaging Eq.~\ref{eq:overlap} over all window pairs in
$I_c\times I_d$ factors each product into two channel means. In A6 this gives
\[
 0\leq (K_{\mathrm{ch}})_{cd}
 \leq \sum_{s=1}^{S}K_s\bar{\pi}_{c,s}\bar{\pi}_{d,s}
 =8\langle\bar{\pi}_c,\bar{\pi}_d\rangle .
\]
Thus limited overlap in bank use constrains channel similarity even when the channels contain different numbers of windows.

This is a descriptive projection. The implemented
predictor averages scalar scores after the nonlinear window head.
Applying that head to an average feature vector would generally give
a different result. Neither kernel enters training or inference, and
the model performs no graph message passing.

\subsection{Prediction Heads and Resection-Aware Aggregation}

For each segment, the pathology head outputs
\[
 \hat s_{icm}=\sigma(H_{\mathrm{path}}(z_{icm}))\in[0,1].
\]
The channel score is the mean over one-minute windows,
\[
 \hat s_{ic}=\frac{1}{M_{ic}}\sum_{m=1}^{M_{ic}}\hat s_{icm}.
\]
Let $\mathcal{R}_i\subseteq\mathcal{C}_i$ denote the resected channels. The
resection ratio is
\[
 \widehat{RR}_i=\frac{\sum_{c\in\mathcal{R}_i}\hat s_{ic}}
 {\sum_{c\in\mathcal{C}_i}\hat s_{ic}+\varepsilon}.
\]
We also compute inside- and outside-resection burden summaries,
\[
 b_i^{\mathrm{in}}=\frac{1}{|\mathcal{R}_i|+\varepsilon}\sum_{c\in\mathcal{R}_i}\hat s_{ic},
\qquad
 b_i^{\mathrm{out}}=\frac{1}{|\mathcal{C}_i\setminus\mathcal{R}_i|+\varepsilon}
 \sum_{c\in\mathcal{C}_i\setminus\mathcal{R}_i}\hat s_{ic},
\]
and form a patient vector
\[
 r_i=[\widehat{RR}_i,\ b_i^{\mathrm{in}},\ b_i^{\mathrm{out}},\
 b_i^{\mathrm{in}}-b_i^{\mathrm{out}}].
\]
Here $\varepsilon>0$ stabilizes the denominators. For an empty channel group, the corresponding expression returns zero, which must be distinguished from an observed mean of zero. The ratio $\widehat{RR}_i$ measures relative score coverage, while
$b_i^{\mathrm{in}}$ and $b_i^{\mathrm{out}}$ retain mean score levels. To see
why these quantities are complementary, consider a common positive rescaling
of a patient's channel scores. Ignoring the numerical stabilizer when the
total score is positive, this rescaling leaves the ratio unchanged but changes
both means proportionally. Thus patients with similar relative coverage can
have different mean score levels. The difference
$b_i^{\mathrm{in}}-b_i^{\mathrm{out}}$ is an explicit contrast feature; it is
algebraically determined by the two means and adds no independent information.
These are summaries of model scores, not measurements of tissue volume.

The outcome head predicts
\[
 \hat y_i^{\mathrm{out}}=\sigma(H_{\mathrm{out}}(r_i)).
\]

The resection set is an input to this endpoint. The analysis therefore models
outcome conditional on the recorded resection; it does not demonstrate a
presurgical prediction that is independent of a resection plan, or identify
an optimal resection. The channel set entering $r_i$ must be selected without
using $y_i^{\mathrm{out}}$. Clean-label eligibility for the channel task and
input eligibility for the patient task are separate decisions.

\subsection{Loss Function}

All loss terms use training data only. The channel-level pathology loss is
computed on clean labeled training channels,
\[
 \mathcal{L}_{\mathrm{channel}}=
 \frac{1}{|\mathcal{D}_{\mathrm{ch}}|}
 \sum_{(i,c)\in\mathcal{D}_{\mathrm{ch}}}
 \BCE(y^{\mathrm{ch}}_{ic},\hat s_{ic}).
\]
For the set $\mathcal{I}_{\mathrm{out}}$ of outcome-labeled training patients, the patient-level outcome loss is
\[
 \mathcal{L}_{\mathrm{outcome}}=
 \frac{1}{|\mathcal{I}_{\mathrm{out}}|}\sum_{i\in\mathcal{I}_{\mathrm{out}}}\BCE(y_i^{\mathrm{out}},\hat y_i^{\mathrm{out}}).
\]
In an optional extension, an auxiliary event loss can be applied to the
corresponding segment/event examples,
\[
 \mathcal{L}_{\mathrm{event}}=
 \frac{1}{|\mathcal{D}_{\mathrm{event}}|}\sum_{j\in\mathcal{D}_{\mathrm{event}}}
 \BCE(y_j^{\mathrm{event}},\hat y_j^{\mathrm{event}}),
\]
and when anatomical labels are available, anatomy decoding uses cross-entropy,
\[
 \mathcal{L}_{\mathrm{anat}}=-\frac{1}{|\mathcal{D}_{\mathrm{anat}}|}
 \sum_{j\in\mathcal{D}_{\mathrm{anat}}}\sum_{a}y_{ja}^{\mathrm{anat}}
 \log \hat y_{ja}^{\mathrm{anat}}.
\]
Source regularization is implemented as a domain-confusion penalty. If
$D_\psi(z)$ predicts the acquisition center, the center loss is
\[
 \mathcal{L}_{\mathrm{center}}=-\frac{1}{N_b}\sum_{b=1}^{N_b}\sum_{q=1}^{Q}
 y_{bq}^{\mathrm{center}}\log D_\psi(z_b)_q,
\]
and gradient reversal makes the feature extractor oppose source
classification while the supervised losses promote clinical prediction.
A calibration penalty can be written as a Brier-type surrogate,
\[
 \mathcal{L}_{\mathrm{calib}}=\frac{1}{N_b}\sum_{b=1}^{N_b}(\hat p_b-y_b)^2.
\]
The event, anatomy, and calibration terms are optional
auxiliary objectives in the full framework specification. They are not assigned
nonzero weights in the documented A6 configuration used for the main results.
The active A6 objective is therefore
\begin{align}
 \mathcal{L}_{\mathrm{A6}}=\;&
 \lambda_{\mathrm{channel}}\mathcal{L}_{\mathrm{channel}}
 +\lambda_{\mathrm{outcome}}\mathcal{L}_{\mathrm{outcome}}
 +\lambda_{\mathrm{inv}}\mathcal{L}_{\mathrm{inv}} \nonumber\\
 &+\lambda_{\mathrm{strata}}\mathcal{L}_{\mathrm{strata}}
 +\lambda_{\mathrm{center}}\mathcal{L}_{\mathrm{center}}.
 \label{eq:total_loss}
\end{align}
For configurations that explicitly activate auxiliary supervision,
\[
 \mathcal{L}_{\mathrm{full}}
 =
 \mathcal{L}_{\mathrm{A6}}
 +\lambda_{\mathrm{event}}\mathcal{L}_{\mathrm{event}}
 +\lambda_{\mathrm{anat}}\mathcal{L}_{\mathrm{anat}}
 +\lambda_{\mathrm{calib}}\mathcal{L}_{\mathrm{calib}}.
\]
Equation~\ref{eq:total_loss} is the forward loss with gradient reversal on
the source-classifier path. If $\Theta$ denotes the representation and clinical
head parameters, and $\psi$ the source-classifier parameters, the corresponding
optimization directions are
\[
 \min_{\Theta}\left(\mathcal{L}_{\mathrm{other}}
       -\lambda_{\mathrm{center}}\mathcal{L}_{\mathrm{center}}\right),
 \qquad \min_{\psi}\mathcal{L}_{\mathrm{center}},
\]
where $\mathcal{L}_{\mathrm{other}}$ contains the four non-adversarial terms in
Eq.~\ref{eq:total_loss}. Minimizing the positive source cross-entropy with
respect to the encoder without gradient reversal would have the opposite
effect.
The documented active loss weights are reported in Table~\ref{tab:arch}.

\subsection{Training and Inference Procedure}

Training alternates between segment-level representation learning and aggregated
channel/patient supervision. In each mini-batch, raw and time-frequency views
are encoded, nuisance-transformed pairs are used for $\mathcal{L}_{\mathrm{inv}}$,
prototype affinities are computed, and segment scores are aggregated to channel
scores when channel labels are available. At inference time, no augmentation is
required: each held-out one-minute segment is scored once, channel scores are
obtained by averaging, and patient-level outcome probabilities are computed
from the resection-aware summary vector.
\subsection{Implementation and Reproducibility}

The training protocol selects the checkpoint with the highest validation AUROC and reserves the test split for evaluation. Table~\ref{tab:arch} summarizes the model and training settings.
\subsection{Experimental Protocol}
\label{sec:protocol}

\subsubsection{Primary Benchmark Endpoint}

The main endpoint is pathological brain region identification under the
Omni-\ieeg{} label definition.
We report the area under the receiver operating characteristic curve (AUROC) and the area under the precision-recall curve (AUPRC). The primary unit of evaluation is the channel. Window scores provide a secondary measure of discrimination before averaging. Our primary comparisons use ranking metrics. We also assess how prevalence affects precision at a fixed operating point.

\subsubsection{Patient-Level Endpoint}

We evaluate the outcome head using $r_i$ and Engel class I as the positive outcome. The published benchmark uses the resection ratio alone~\citep{duan2026omni}. To relate AUPRC to the positive fraction $p$ at each prediction level, we calculate
\[
 S_{\mathrm{PR}}=\frac{\mathrm{AUPRC}-p}{1-p}.
\]
This descriptive score is zero at the prevalence reference and one for perfect ranking. We calculate it from the reported rounded values.

\subsubsection{Auxiliary Tasks}

Event-level HFO classification and anatomical decoding are optional
extensions of the architecture. Their losses are inactive in the
documented A6 configuration and are not evaluated as additional
endpoints in this study.

\subsubsection{Configuration Study}

The configuration study compares combinations of modeling components:
raw waveform input, time-frequency input, nuisance-invariance regularization,
prototype-based atlas structure, resection-aware outcome supervision, and
source-adversarial regularization.
We evaluated all configurations on the same internal split.
Variants A0 and A1 are raw-only and TF-only single-view baselines,
respectively. A2 activates both signal views together with the invariance loss.
Because A2 changes both the signal-view composition and the invariance
objective, the A1$\to$A2 difference is not interpreted as the isolated effect
of $\mathcal{L}_{\mathrm{inv}}$. We therefore compare configurations without attributing differences to individual components.

\subsubsection{Performance by source}
Open iEEG, HUP and SourceSink provide SOZ annotations. Zurich lacks these annotations~\citep{duan2026omni}. The source analyses describe variation within the internal split. Patients from a given source may appear in both the training and test cohorts.

\subsubsection{Statistical reporting}
\label{sec:stats}
We report point estimates from one run with a fixed seed. We compare models on the same internal split. The estimates lack confidence intervals and do not quantify variation across training runs. A resampling analysis would need to sample patients to preserve dependence between channels and windows.

\section{Results}
\label{sec:results}

\subsection{Discrimination on the held-out split}
Table~\ref{tab:main_results} reports the results at each prediction level. For channels, the absolute difference between SMANet and the raw baseline was 0.115 in AUROC and 0.160 in AUPRC. For windows, the corresponding differences were 0.110 and 0.135. Both metrics favored SMANet in each of the three sources with channel labels (Table~\ref{tab:per_center}). These are descriptive comparisons within a single split.

\begin{table}[htbp]
\centering
\arrayrulecolor{tabrule}
\caption{Discrimination by prediction level. The positive fraction $p$ refers to the evaluation population for each task. $S_{\mathrm{PR}}$ expresses the fraction of the interval from prevalence to perfect precision-recall area covered by each model.}
\label{tab:main_results}
\small
\renewcommand{\arraystretch}{1.13}
\begin{tabular}{llrrrr}
\toprule
\rowcolor{tablehead}
\tabhead{Level} & \tabhead{Model} & \tabhead{$p$} & \tabhead{AUROC} & \tabhead{AUPRC} & \tabhead{$S_{\mathrm{PR}}$} \\
\midrule
Window & Raw baseline & 0.061 & 0.705 & 0.220 & 0.169 \\
Window & SMANet & 0.061 & 0.815 & 0.355 & 0.313 \\
\midrule
Channel & Raw baseline & 0.074 & 0.740 & 0.300 & 0.244 \\
Channel & SMANet & 0.074 & 0.855 & 0.460 & 0.417 \\
\midrule
Patient & SMANet & 0.686 & 0.775 & 0.865 & 0.570 \\
\bottomrule
\end{tabular}
\end{table}

\begin{figure}[htbp]
    \centering
    \includegraphics[width=\linewidth]{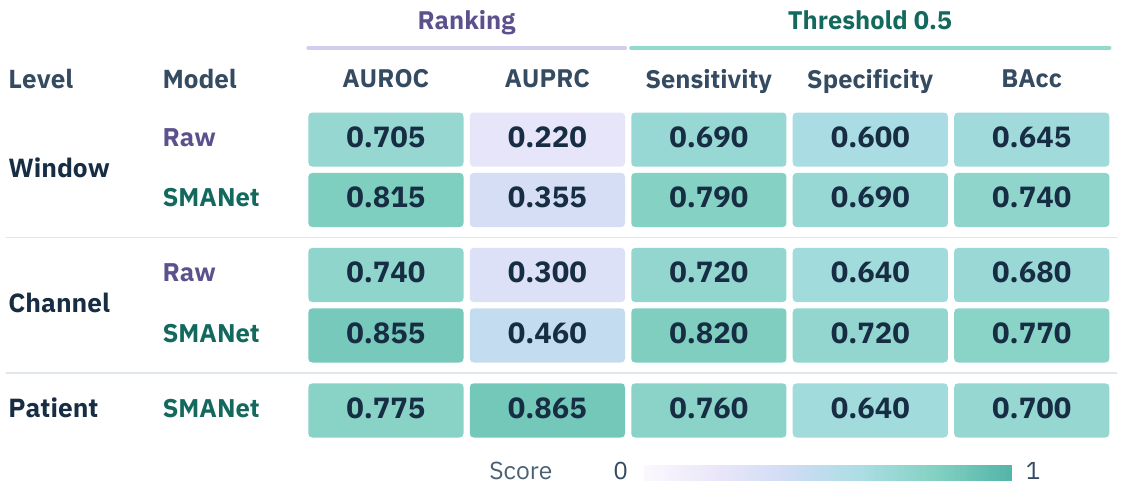}
\caption{Discrimination and threshold metrics by task. All cells share a scale from 0 to 1. Balanced accuracy (BAcc) is the mean of sensitivity and specificity. The patient row evaluates the resection-aware outcome head.}
\label{fig:test_heatmap}
\end{figure}

\begin{figure}[htbp]
    \centering
    \includegraphics[width=\linewidth]{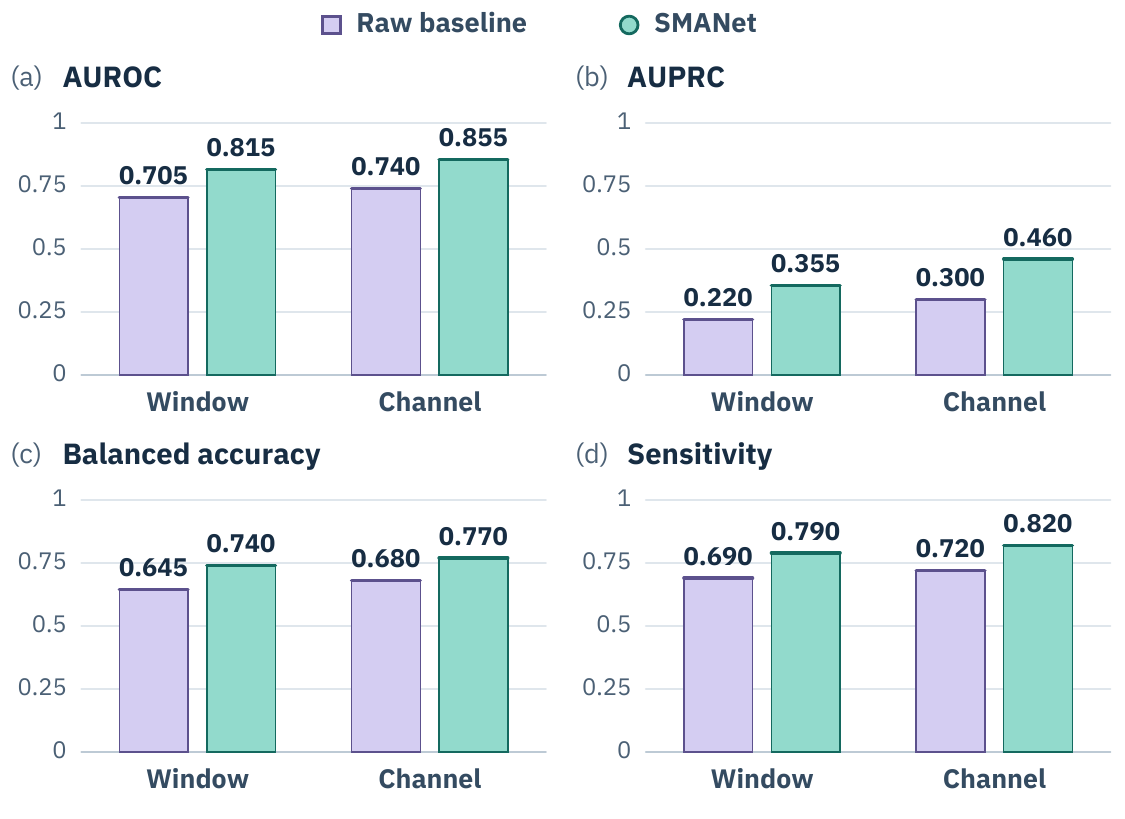}
\caption{Window and channel performance on the internal test split. Panels (c) and (d) use the decision threshold of 0.5.}
\label{fig:metric_bars}
\end{figure}

Figure~\ref{fig:test_heatmap} summarizes discrimination across the three tasks. At the channel level, SMANet increased sensitivity from 0.720 to 0.820 and specificity from 0.640 to 0.720 at a threshold of 0.5 (Figure~\ref{fig:metric_bars} and Table~\ref{tab:pool}).
\FloatBarrier

The prevalence reference differs sharply between the two clinical tasks (Analysis plot~\ref{fig:prref}). At the channel level, the SMANet AUPRC exceeds prevalence by 0.386. At the patient level the difference is 0.179. The larger patient AUPRC alone therefore gives little information about the relative difficulty of the tasks.

\begin{analysisplot}[htbp]\centering
\centering
\includegraphics[width=\linewidth]{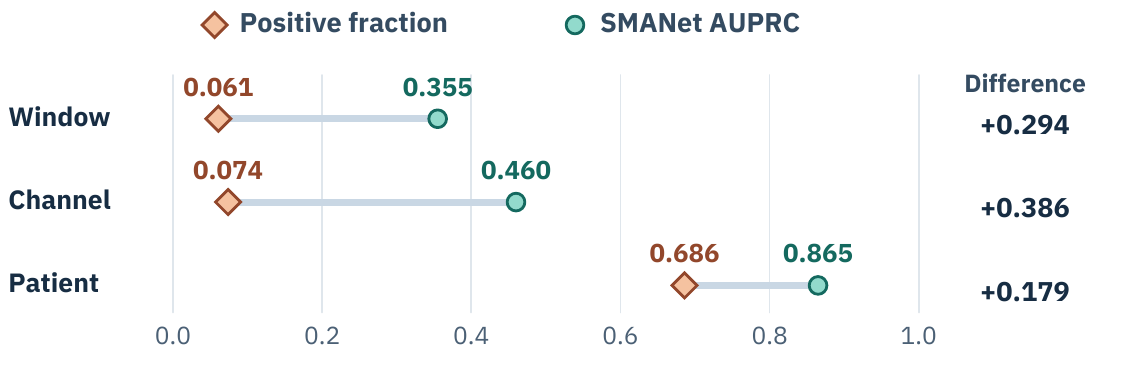}
\caption{SMANet precision-recall area and the prevalence reference for each task. The distance between the markers equals AUPRC minus the positive fraction.}
\label{fig:prref}
\end{analysisplot}
\FloatBarrier

\subsection{Effect of prevalence on precision}
\label{sec:pool}

We examine how the proportion of SOZ-positive channels affects the interpretation of a positive prediction. For this analysis, each observation within a prediction level receives equal weight.

Let $p$ denote prevalence, $a$ sensitivity, and $b$ specificity at a score threshold of 0.5. The implied fraction above or at the threshold is $h=pa+(1-p)(1-b)$. The positive fractions in the two score groups are
\[
 q_+=\frac{pa}{h},\qquad q_-=\frac{p(1-a)}{1-h}.
\]
Here $q_+$ is precision and $q_-$ is the proportion of positive labels among observations scored below 0.5. Table~\ref{tab:pool} gives the inputs for each task.

\begin{table}[htbp]
\centering
\arrayrulecolor{tabrule}
\caption{Operating points at a threshold of 0.5. The positive fraction $p$ refers to the target label at each level. Balanced accuracy gives equal weight to sensitivity and specificity.}
\label{tab:pool}
\small
\setlength{\tabcolsep}{4.65pt}
\renewcommand{\arraystretch}{1.13}
\begin{tabular}{llrrrr}
\toprule
\rowcolor{tablehead}
\tabhead{Level} & \tabhead{Model} & \tabhead{$p$} & \tabhead{Sensitivity} & \tabhead{Specificity} & \tabhead{Balanced accuracy} \\
\midrule
Window & Raw & 0.061 & 0.690 & 0.600 & 0.645 \\
Window & SMANet & 0.061 & 0.790 & 0.690 & 0.740 \\
\midrule
Channel & Raw & 0.074 & 0.720 & 0.640 & 0.680 \\
Channel & SMANet & 0.074 & 0.820 & 0.720 & 0.770 \\
\midrule
Patient & SMANet & 0.686 & 0.760 & 0.640 & 0.700 \\
\bottomrule
\end{tabular}
\end{table}

At a channel prevalence of 7.4\%, the implied true positive fraction increases from $0.074\times0.720=0.05328$ to $0.074\times0.820=0.06068$. The corresponding false positive fraction decreases from $0.926\times0.360=0.33336$ to $0.926\times0.280=0.25928$ (Analysis plot~\ref{fig:mass}). False positives still outnumber true positives because most channels are SOZ-negative.

\begin{analysisplot}[htbp]\centering
\centering
\includegraphics[width=\linewidth]{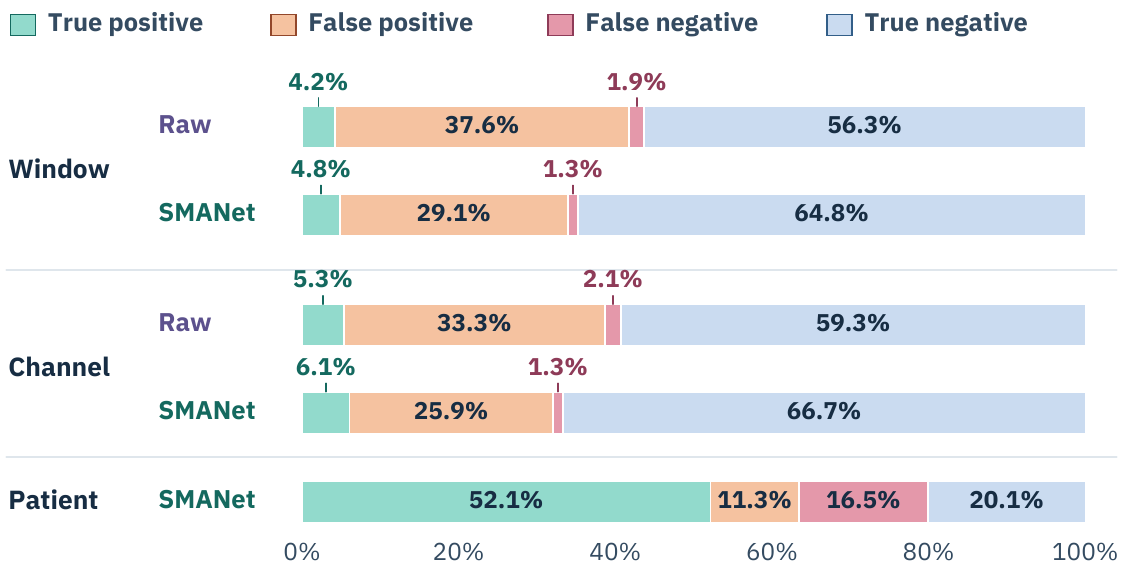}
\caption{Implied distribution of decisions at the 0.5 threshold. Each bar sums to one under the pooling assumption. Continuous scores within each group are unknown.}
\label{fig:mass}
\end{analysisplot}

\paragraph{What can be inferred about calibration}
Let $\mu_+$ and $\mu_-$ be the mean scores in the upper and lower groups. Since $\mu_+\geq 0.5$ and $\mu_-<0.5$, the two-bin absolute calibration error satisfies
\begin{align*}
 E_2 &= h|\mu_+-q_+|+(1-h)|\mu_--q_-|\\
 &\geq h\max(0,0.5-q_+) + (1-h)\max(0,q_{-}-0.5).
\end{align*}
For SMANet channels the implied positive fractions are 0.190 in the upper group and 0.020 in the lower group (Analysis plot~\ref{fig:groups}). The conditional lower bound on $E_2$ is $0.5\times0.31996-0.06068=0.09930$. The exact error and a reliability curve require the individual scores. If the reported inputs use different populations or weights, this bound does not apply to the empirical model.

\begin{analysisplot}[htbp]\centering
\centering
\includegraphics[width=\linewidth]{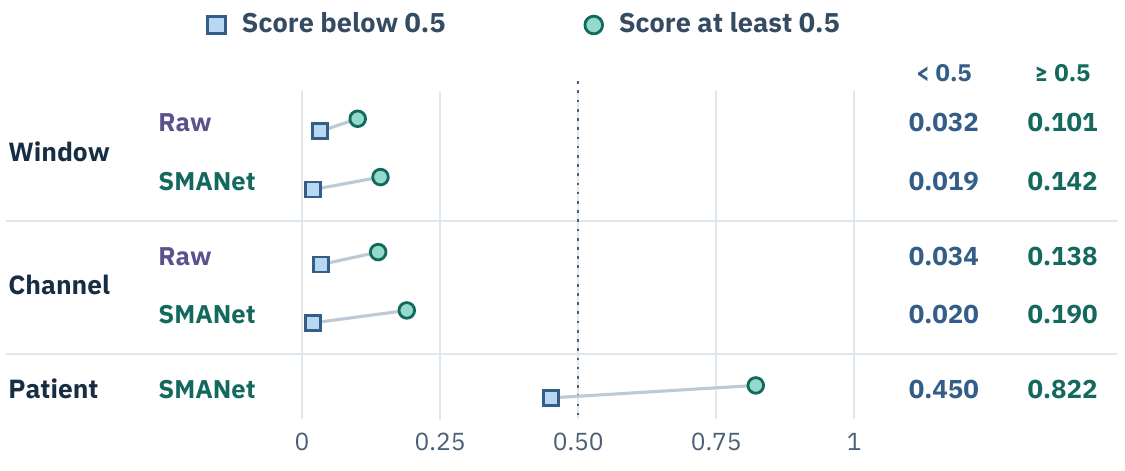}
\caption{Conditional positive fractions below and above the decision threshold, computed from the same inputs as Table~\ref{tab:pool}. The dotted line marks 0.5. The markers represent two group fractions, not a fitted calibration curve.}
\label{fig:groups}
\end{analysisplot}
\FloatBarrier

\subsection{Operating points and class imbalance}
\begin{figure}[htbp]
\centering
\includegraphics[width=\linewidth]{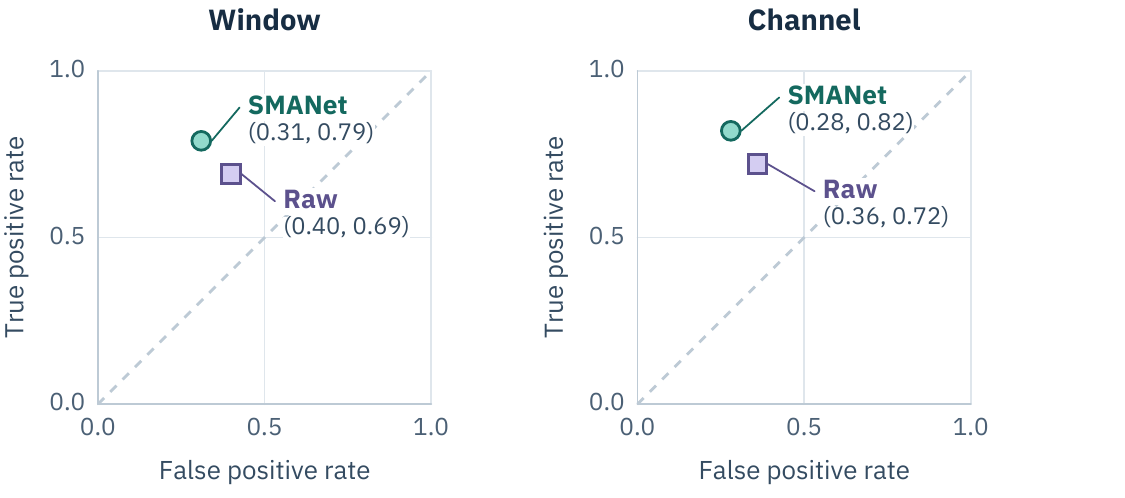}
\caption{Operating points at a threshold of 0.5. Each marker pairs the false positive rate with sensitivity. The diagonal marks equal true and false positive rates.}
\label{fig:operating}
\end{figure}

\begin{figure}[htbp]
\centering
\includegraphics[width=\linewidth]{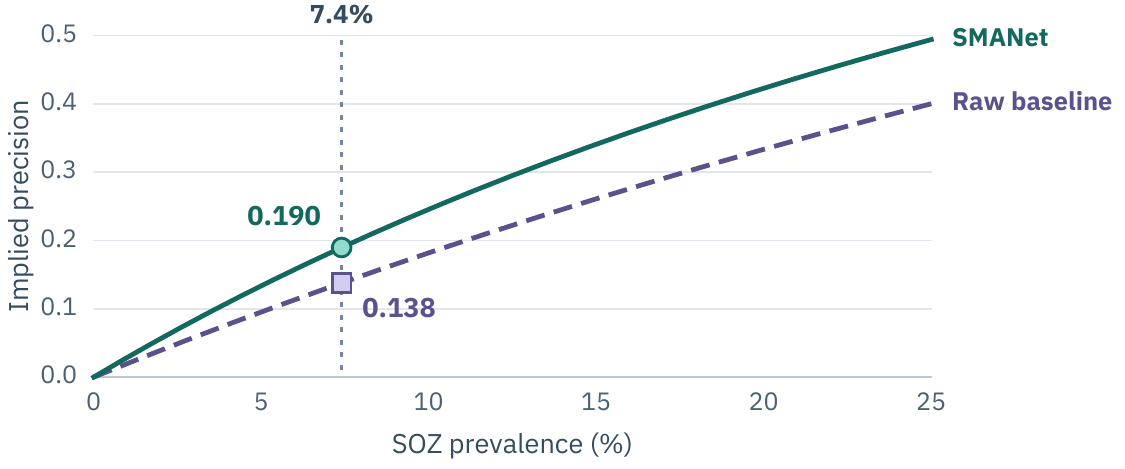}
\caption{Channel precision as a function of prevalence. Each curve evaluates $q_+(p)$ at the fixed channel sensitivity and specificity in Table~\ref{tab:pool}. Markers indicate the study prevalence.}
\label{fig:prevalence_ppv}
\end{figure}

At the channel level, the false positive rate falls from 0.36 to 0.28 while sensitivity rises from 0.72 to 0.82 (Figure~\ref{fig:operating}). Holding these rates fixed, the implied precision at a prevalence of 7.4\% is 0.138 for the baseline and 0.190 for SMANet (Figure~\ref{fig:prevalence_ppv}). The gap depends on the prevalence of positive channels.

\FloatBarrier

\subsection{Source-Wise Diagnostic Analysis}
\label{sec:sourcewise}

Channel performance is evaluated by source where the SOZ target is defined. Omni-\ieeg{} reports that Open iEEG, HUP, and SourceSink contain SOZ
annotations, whereas Zurich contains resection information but no SOZ
annotations~\citep{duan2026omni}. Consequently, channel AUROC and AUPRC are undefined for Zurich. Table~\ref{tab:per_center} lists the internal estimates. The three sources contribute 86,030 windows in total. Both models use the same windows, so the counts are summed only once per source. Pooled AUROC includes comparisons between positive and negative channels from different sources and need not lie within the range of the individual source AUROCs.
\begin{table}[!htbp]
\centering
\arrayrulecolor{tabrule}
\caption{Source-wise channel-level diagnostic analysis on sources with SOZ
annotations. Zurich is explicitly marked N/A for this target.}
\label{tab:per_center}
\small
\renewcommand{\arraystretch}{1.13}
\begin{tabular}{llccc}
\toprule
\rowcolor{tablehead}
\tabhead{Source} & \tabhead{Model} & \tabhead{AUROC} & \tabhead{AUPRC} & \tabhead{Saved windows} \\
\midrule
HUP         & Raw baseline & 0.735 & 0.300 & 40{,}752 \\
HUP         & \OURS{}      & 0.850 & 0.455 & 40{,}752 \\
Open iEEG   & Raw baseline & 0.715 & 0.285 & 36{,}800 \\
Open iEEG   & \OURS{}      & 0.835 & 0.440 & 36{,}800 \\
SourceSink  & Raw baseline & 0.705 & 0.260 & 8{,}478  \\
SourceSink  & \OURS{}      & 0.825 & 0.390 & 8{,}478  \\
Zurich      & Raw baseline & N/A   & N/A   & N/A \\
Zurich      & \OURS{}      & N/A   & N/A   & N/A \\
\bottomrule
\end{tabular}
\end{table}
\FloatBarrier

\begin{figure}[!htbp]
\centering
      \includegraphics[width=\linewidth]{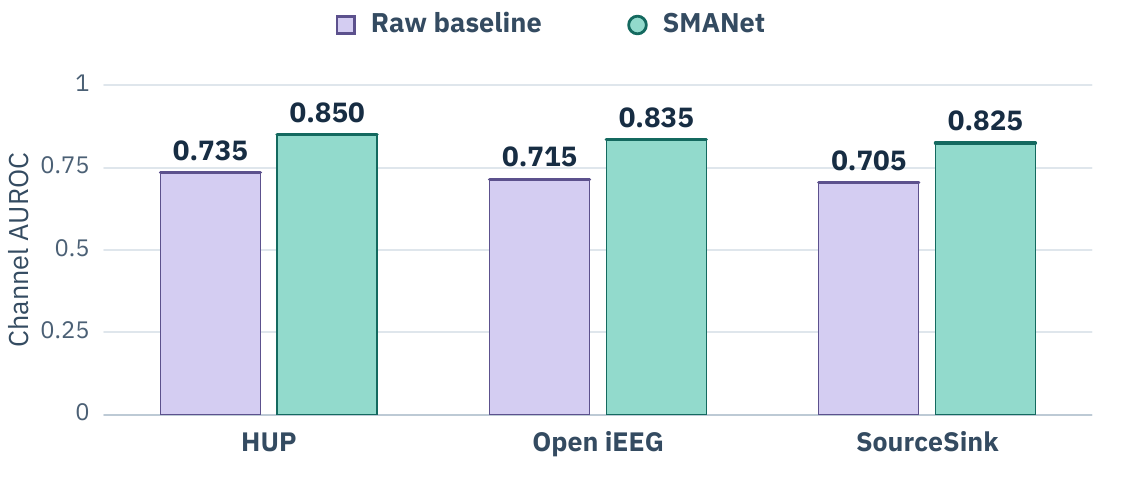}
    \caption{\textbf{Channel AUROC by recording source.} Zurich lacks SOZ labels. The three remaining sources contribute to the internal evaluation.}
\label{fig:per_center_original}
\end{figure}

Figure~\ref{fig:per_center_original} compares the absolute AUROCs by source.
\FloatBarrier

Across the three sources, the channel AUROC difference ranged from 0.115 to 0.120. The AUPRC difference ranged from 0.130 to 0.155 (Analysis plot~\ref{fig:per_center}). The smallest AUPRC difference occurred on SourceSink.

\begin{analysisplot}[htbp]\centering
\centering
\includegraphics[width=\linewidth]{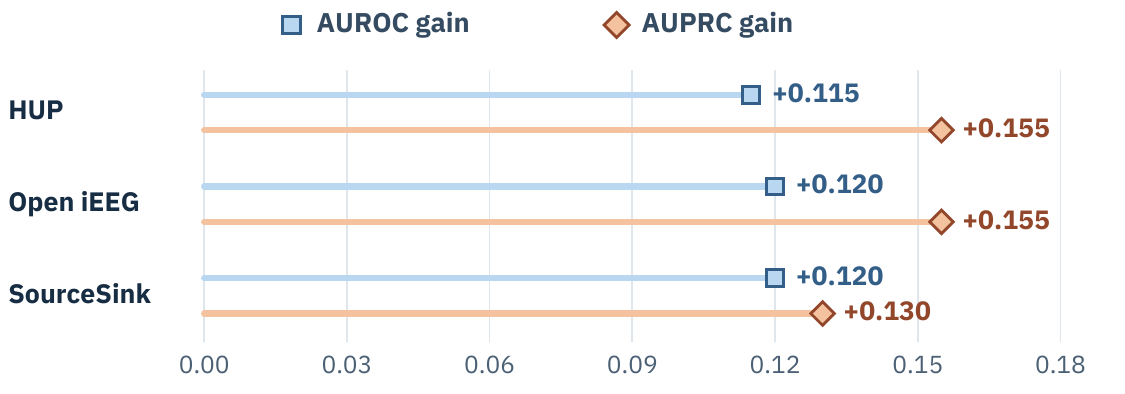}
\caption{Differences in channel discrimination by source, computed as SMANet minus the raw baseline using Table~\ref{tab:per_center}.}
\label{fig:per_center}
\end{analysisplot}
\FloatBarrier
\subsection{Selected Configuration Analysis}
\label{sec:ablation}

\begin{figure}[htbp]
\centering
\includegraphics[width=\linewidth]{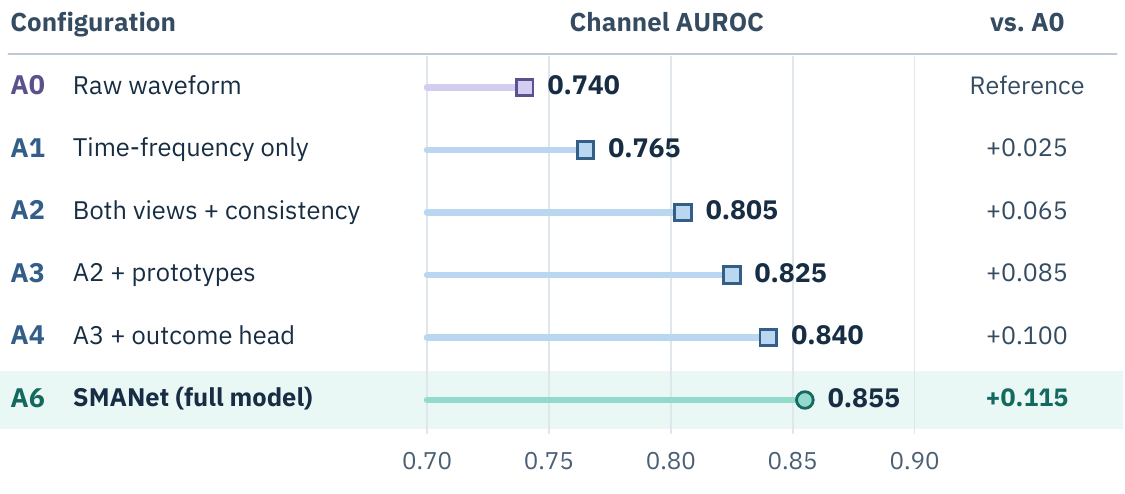}
\caption{Channel discrimination across configurations on the internal test split. Each point represents one configuration. The last column gives the change in AUROC relative to the raw waveform baseline (A0). A2 and A3 share both signal views and the consistency objective.}
\label{fig:config}
\end{figure}

Figure~\ref{fig:config} compares six configurations on the same split. Channel AUROC increased from 0.805 in A2 to 0.825 in A3 with the addition of prototypes. A2 changed both the input views and the consistency objective relative to A1. Table~\ref{tab:ablation} also gives outcome AUROC for the two configurations with an outcome head.

\begin{table}[htbp]
\centering
\arrayrulecolor{tabrule}
\caption{Selected configuration study. Values are single-seed held-out point
estimates under the same internal evaluation protocol. The sequence is not a
factorial ablation, and differences between rows should not be interpreted as
isolated component effects.}
\label{tab:ablation}
\small
\renewcommand{\arraystretch}{1.13}
\begin{tabular}{lcc}
\toprule
\rowcolor{tablehead}
\tabhead{Configuration} & \tabhead{Ch.\ AUROC} & \tabhead{Out.\ AUROC} \\
\midrule
A0 Raw only                & 0.740 & N/A \\
A1 Time-frequency only        & 0.765 & N/A \\
A2 Raw + Morlet + consistency       & 0.805 & N/A \\
A3 A2 + prototype atlas    & 0.825 & N/A \\
A4 A3 + outcome head       & 0.840 & 0.765 \\
A6 Full model, \OURS{} & 0.855 & 0.775 \\
\bottomrule
\end{tabular}
\end{table}
\FloatBarrier
\subsection{Published Omni-\ieeg{} Benchmark Context}
\label{sec:comparison}

Table~\ref{tab:direct_bench} presents published results for Task~2 of Omni-iEEG~\citep{duan2026omni} alongside the internal estimates. The published split differs from our split. Moreover, the published outcome score is the resection ratio (RR), whereas SMANet uses a learned head. These differences preclude a direct ranking.

\begin{table}[htbp]
\centering
\arrayrulecolor{tabrule}
\caption{Channel and outcome AUROCs by evaluation protocol. RR denotes the resection ratio. The raw waveform baseline serves as the internal comparator for channel localization.}
\label{tab:direct_bench}
\small
\setlength{\tabcolsep}{5pt}
\renewcommand{\arraystretch}{1.13}
\begin{tabular}{llrrl}
\toprule
\rowcolor{tablehead}
\tabhead{Method} & \tabhead{Split} & \tabhead{Channel} & \tabhead{Outcome} & \tabhead{Score} \\
\midrule
PyHFO-Omni$_{\mathrm{spkHFO}}$ & Published & 0.7351 & 0.7438 & RR \\
SEEG-Net & Published & 0.7850 & 0.5952 & RR \\
CLAP & Published & 0.7684 & 0.6770 & RR \\
TimeConv-CNN & Published & 0.8061 & 0.7380 & RR \\
\midrule
Raw baseline & Internal & 0.740 & N/A & N/A \\
SMANet & Internal & 0.855 & 0.775 & Head \\
\bottomrule
\end{tabular}
\end{table}
\FloatBarrier

\begin{figure}[htbp]
    \centering
    \includegraphics[width=\linewidth]{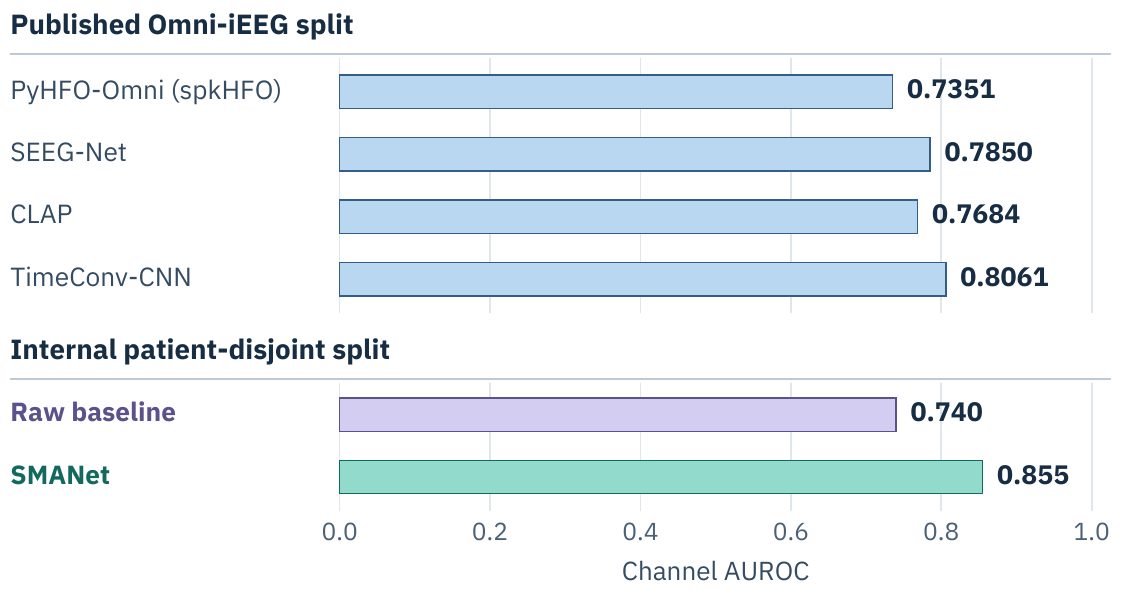}
    \caption{\textbf{Channel AUROC for selected methods.} The published and internal estimates use different patient splits. Table~\ref{tab:direct_bench} gives the corresponding outcome measures and includes the PyHFO-Omni reference.}
\label{fig:external_context_auc}
\end{figure}
\FloatBarrier

Among the published segment models in Fig.~\ref{fig:external_context_auc}, TimeConv-CNN had the highest channel AUROC (0.8061).

\subsection{Broader State-of-the-Art Context}
\label{sec:sota_context}

Table~\ref{tab:sota_context} positions \OURS{} relative to broader work on
HFO refinement, interictal SOZ localization, connectivity-based localization,
and joint localization and outcome prediction. Differences in cohorts, labels and endpoints limit cross-study comparisons. In SMANet, prototype affinities describe similarity between recordings. Their clinical interpretation depends on the signal patterns associated with each prototype.

\begin{table}[H]
\centering
\arrayrulecolor{tabrule}
\caption{Broader state-of-the-art context. Studies differ in cohorts,
labels, inputs, and evaluation protocols and are therefore not all directly comparable.}
\label{tab:sota_context}
\scriptsize
\setlength{\tabcolsep}{2.3pt}
\renewcommand{\arraystretch}{1.04}
\begin{tabularx}{\textwidth}{L{0.178\textwidth}L{0.127\textwidth}L{0.164\textwidth}L{0.15\textwidth}>{\raggedright\arraybackslash}X}
\toprule
\rowcolor{tablehead}
\tabhead{Method / study} & \tabhead{Data setting} & \tabhead{Primary target} & \tabhead{Evaluation} & \tabhead{Relation to present work} \\
\midrule
eHFO refinement \citep{zhang2022refining}
& Event-level data
& Epileptogenic HFO refinement
& Event classification
& Event-level pathology; different target. \\
\addlinespace[2.2pt]
PyHFO / PyHFO 2.0 \citep{zhang2024pyhfo,ding2025pyhfo2}
& HFO workflow
& HFO detection and classification
& Task-dependent
& Complementary HFO framework. \\
\addlinespace[2.2pt]
SEEG-Net \citep{wang2022seegnet}
& Multicenter SEEG
& Pathological activity
& Cross-subject metrics
& Relevant Omni-\ieeg{} baseline. \\
\addlinespace[2.2pt]
MEBM-SC \citep{wang2022mebmsc}
& Interictal SEEG
& SOZ localization
& Acc., sens., spec.
& Related localization; different protocol. \\
\addlinespace[2.2pt]
Normative mapping \citep{taylor2022normative}
& Interictal \ieeg{}
& Epileptogenic tissue
& Localization utility
& Related normative localization. \\
\addlinespace[2.2pt]
Connectivity ML \citep{pilet2025predicting}
& Interictal \ieeg{}
& SOZ localization
& Localization metrics
& Connectivity-based localization. \\
\addlinespace[2.2pt]
Dual-task GNN \citep{amir2025dualtask}
& SEEG cohort
& SOZ + outcome
& Task-specific
& Joint task; different cohort. \\
\addlinespace[2.2pt]
Riemannian prototypes \citep{khodabandelou2026argspd}
& Public \ieeg{} cohort
& Channel-level SOZ
& AUC reported
& SPD/AIRM geometry; different protocol. \\
\addlinespace[2.2pt]
Prototype and contrastive learning \citep{gao2024prototype}
& Intracranial EEG
& Seizure prediction
& Different endpoint
& Prior prototype method; not SOZ localization. \\
\addlinespace[2.2pt]
\OURS{}
& Omni-\ieeg{}
& Pathology + outcome
& AUC 0.855 / 0.775
& Gated prototypes and resection-aware aggregation. \\
\bottomrule
\end{tabularx}
\end{table}
\FloatBarrier
Table~\ref{tab:sota_context} distinguishes related tasks and modeling
choices. For \OURS{}, the central design choice is signal-dependent
prototype weighting followed by channel and resection-aware aggregation.
The quantitative internal comparison is in Table~\ref{tab:main_results};
the other studies define context and relevant comparators.

\subsection{Patient-Level Outcome Analysis}

For Engel class I, SMANet achieved AUROC 0.775 and AUPRC 0.865. At a positive fraction of 0.686, the descriptive score $S_{\mathrm{PR}}$ was 0.570. The prediction is conditional on the recorded surgery. Evaluating alternative resection plans would require a different study design.

\section{Discussion}\label{sec:discussion}
\subsection{What the prototype representation captures}
Proposition~\ref{prop:kernel} explains one limit on similarity between windows. A large coordinate in the
prototype representation requires both a close match and a high weight for
the corresponding bank. A small coordinate is ambiguous because either
factor can suppress it. Inspecting the gate and the distances separately
would help distinguish these cases. A useful test would compare nearest
windows for each prototype across patients and recording sources, then
ask whether the same patterns recur in held-out patients. The present
evaluation does not establish a correspondence between individual
prototypes and clinician-defined events.

\subsection{Interpreting shared prototypes across sensors}
\label{sec:transfer}
Two channels can have similar prototype profiles even when their high-scoring windows occur at different times. The averaging in Section~\ref{sec:graph} discards temporal alignment. A large kernel entry therefore describes shared signal patterns and cannot by itself establish anatomical connectivity, propagation direction or a causal link.

A related question arises in cyber-physical monitoring. Two sensors can exhibit similar local deviations while occupying different positions in a physical network. The prototype kernel could provide a measure of behavioral similarity alongside a known network topology. One test would compare localization using the original sensor scores, aggregation over physical neighbors, and aggregation over neighbors selected by prototype similarity. Such a comparison would require independent sensor data and incident labels. Applications to attack localization and graph neural networks remain untested.

\subsection{Localization and outcome modeling}

The internal comparison shows higher channel-level discrimination for
\OURS{} than for the raw-signal baseline, with AUROC increasing from 0.740
to 0.855 and AUPRC from 0.300 to 0.460. The SMANet outcome head achieved an AUROC of 0.775. Together, these results suggest that the combined
representation and aggregation pipeline captures information relevant to
both localization and postoperative outcome. They assess the full model,
however, rather than the independent contribution of each component.

Recent work provides complementary perspectives on these findings.
Partamian et al.~\citep{partamian2025interictal} extracted interictal
spatiotemporal networks and used network focality and proximity to the
resection for surgical outcome prediction. This supports studying the spatial
relationship between interictal evidence and the resection, while differing
from the gated prototype channel representation evaluated here. The studies
should not be ranked directly because their cohorts, features, and evaluation
protocols differ. Omni-\ieeg{}~\citep{duan2026omni}, published in 2026,
further emphasizes harmonized clinical metadata and common evaluation tasks
across heterogeneous sources. Using that resource enables a multicenter
analysis, but our internal split does not reproduce its published benchmark
protocol. Accordingly, the present results extend this line of research
through a particular representation and aggregation design, without establishing superiority over these approaches.

The methodological focus is how heterogeneous signal evidence is organized
before channel scoring. Raw and time-frequency features determine both
affinities to learned prototypes and the weights of their banks, allowing
the reference patterns contributing to a prediction to vary with the input.
This connects prototype-based EEG representation
learning~\citep{musellim2022prototype,gao2024prototype} to an interictal
channel-to-patient pipeline. Transformation consistency and source-adversarial
training regularize different sources of variation, while the gate retains
flexibility in the reference patterns used for classification. The prototypes
remain learned discriminative features; their physiological interpretation
would require representative signal examples and assignment-stability analyses.
The evaluated representation is Euclidean, and the optional SPD extension
does not contribute to the reported results.

Resection-aware aggregation provides an explicit link between the two
prediction levels. The resection ratio describes relative score coverage,
whereas mean scores inside and outside the resection retain information
about score magnitude. Patients with similar ratios can therefore have
different inputs to the outcome model. This complements prior joint
localization and outcome modeling~\citep{amir2025dualtask} by making the
resection-conditioned summary explicit. Its clinical interpretation remains
conditional on the recorded surgery: the analysis neither identifies an
optimal resection nor estimates the causal effect of changing a surgical plan.

The published Omni-\ieeg{} results provide context rather than a direct
ranking, because the data splits and outcome scores differ from the internal
evaluation. In particular, the benchmark uses the resection ratio directly,
whereas the internal patient endpoint uses a learned head. Operating-point
results also require a common population and aggregation convention before
they can be interpreted as clinical false-positive burden. Discrimination
gains alone do not establish a suitable
clinical decision threshold or calibrated probabilities.

Several limitations define the scope of these findings. The retrospective
evaluation uses a single training run without confidence intervals, and
source-wise testing includes sources represented during training. The
configuration study changes several components together; matched flat-bank
and isolated consistency comparisons, as well as sensitivity to bank size,
remain necessary to assess the role of gating. The conditional analysis in Section~\ref{sec:pool} uses only the reported operating points. Individual predictions are needed to verify the estimates and assess calibration across the score range.

Finally, the clean-label protocol
excludes ambiguous non-SOZ channels, limiting conclusions about their clinical
use. Patient-level uncertainty estimates, evaluation on unseen sources, and
prospective assessment of calibration and operating thresholds are the next
steps toward clinical validation.

\subsection{Conclusions}
\label{sec:conclusion}

SMANet compares iEEG windows through a shared set of 32 prototypes. The graph formulation shows that the overlap of their gate weights bounds their similarity, and their channel profiles can be compared using only 32 coordinates. On the internal split, channel AUROC increased from 0.740 to 0.855 and AUPRC from 0.300 to 0.460 relative to the raw waveform baseline. Both measures favored SMANet in all three sources with channel labels. The most informative next comparison would hold the prototypes and encoders fixed while replacing the learned gate with uniform weights.

\section*{Acknowledgements and declarations}

\subsection*{Acknowledgements}
The authors acknowledge the investigators who acquired and shared the
Omni-\ieeg{} resource and its underlying public datasets.

\subsection*{Ethics statement}
No new participants were recruited and no new identifiable clinical data were
collected for this study. The analysis uses de-identified public data
distributed through Omni-\ieeg{} and its source resources under their respective
ethical approvals and data-use conditions.

\subsection*{Funding}
Travel expenses for the research visit were partially supported by the French National
Research Agency (ANR) through the GNADiS project (grant ANR-23-IAS4-0002).

\subsection*{Competing interests}
The authors declare that they have no known competing financial interests or
personal relationships that could have appeared to influence the work reported
in this paper.

\subsection*{Data availability}
This study uses the publicly released Omni-\ieeg{} benchmark and its source
datasets, subject to the access conditions and licenses of the corresponding
repositories. The public benchmark does not identify the internal patient split used here.

\subsection*{Code availability}

The code used in this study will be made available by the corresponding author upon reasonable request.

\subsection*{Declaration of generative AI and AI-assisted technologies in the manuscript preparation process}
The authors used OpenAI to assist with drafting, editing, and consistency checks. The authors retain responsibility for the manuscript and its verification.

\FloatBarrier

\end{document}